\documentclass[10pt,twocolumn,letterpaper]{article}

\usepackage[pagenumbers]{cvpr} 

\usepackage{placeins}

\usepackage{colortbl}

\usepackage{algorithm}
\floatstyle{plaintop}\restylefloat{algorithm}  
\usepackage{listings}
\usepackage[most]{tcolorbox}
\definecolor{codebg}{RGB}{248,248,248}
\definecolor{codecolor}{RGB}{0,0,0}
\definecolor{codekeyword}{RGB}{0,40,110}
\definecolor{codestring}{RGB}{125,40,10}
\definecolor{codecomment}{RGB}{0,90,30}
\definecolor{codevar}{RGB}{0,50,120}
\definecolor{codenum}{RGB}{140,40,10}
\lstdefinestyle{pythonstyle}{
  language=Python,
  basicstyle=\fontencoding{T1}\fontfamily{fvm}\selectfont\footnotesize\color{codecolor},
  keywordstyle=\color{codekeyword}\bfseries,
  stringstyle=\color{codestring},
  commentstyle=\color{codecomment}\itshape,
  emph={obs,actions,agent,r_bar,cond,delta,s},
  emphstyle=\color{codevar},
  literate={0}{{{\color{codenum}0}}}{1} {1}{{{\color{codenum}1}}}{1} {-1}{{{\color{codenum}-1}}}{2},
  showstringspaces=false,
  breaklines=true,
  frame=none,
  xleftmargin=0pt,
  aboveskip=0pt,
  belowskip=0pt,
}

\usepackage{pifont}
\newcommand{\cmark}{\ding{51}}
\newcommand{\xmark}{\ding{55}}

\definecolor{cvprblue}{rgb}{0.21,0.49,0.74}
\usepackage[pagebackref,breaklinks,colorlinks,allcolors=cvprblue]{hyperref}

\def\confName{CVPR}
\def\confYear{2027}

\newcommand{\ours}{EgoExoWM\xspace}
\newcommand{\cubeenv}{\textup{\textsc{Cube}}\xspace}
\newcommand{\sceneenv}{\textup{\textsc{Scene}}\xspace}

\newcommand\blfootnote[1]{\begingroup\renewcommand\thefootnote{}\footnote{#1}\addtocounter{footnote}{-1}\endgroup}

\title{\ours: Agent-Environment Factorization for World Models}

\author{Raktim Gautam Goswami$^{1,2,*}$ \quad Prashanth Krishnamurthy$^{2}$ \quad Mike Rabbat$^{1}$ \\ Farshad Khorrami$^{2}$ \quad Yann LeCun$^{1,3}$\\\\
$^{1}$Advanced Machine Intelligence Labs \\ $^{2}$Tandon School of Engineering, New York University\\
$^{3}$Courant Institute, New York University
}

\begin{document}
\twocolumn[{%
\renewcommand\twocolumn[1][]{#1}%
\maketitle
\begin{center}
\vspace{-1.2em}
\includegraphics[width=\textwidth, trim=0 5 0 20, clip]{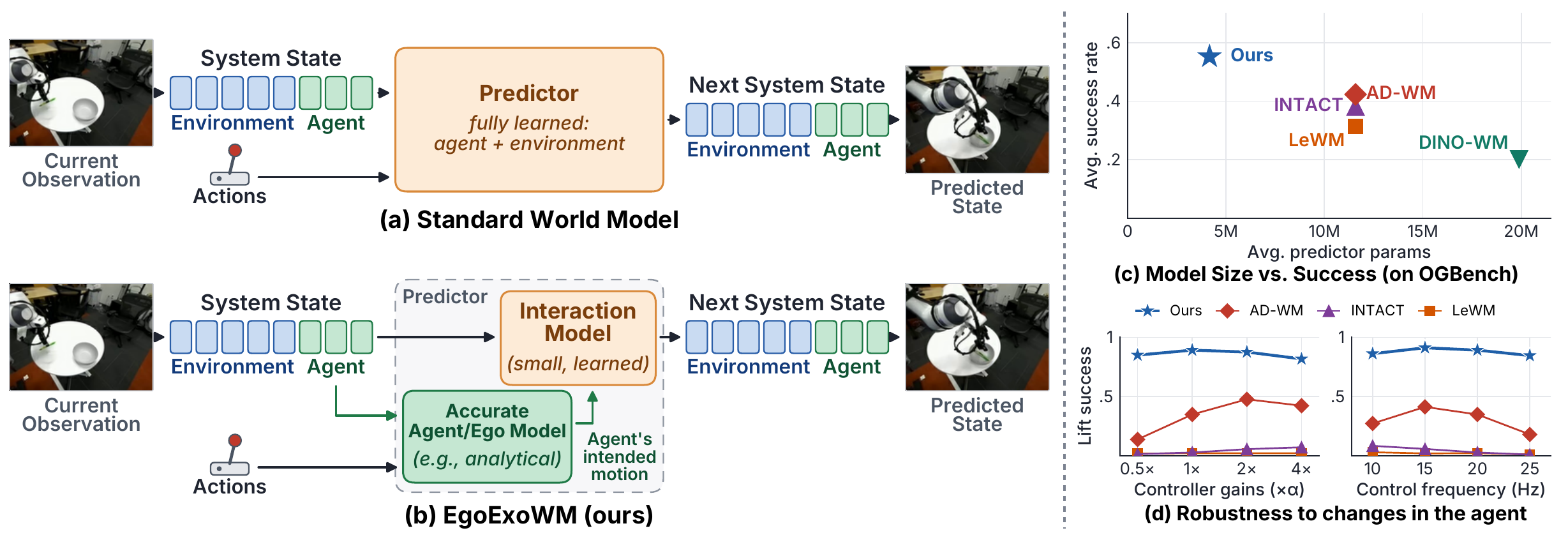}
\captionsetup{hypcap=false}
\captionof{figure}{\ours (ours) leverages the natural split between an agent (ego) and its environment (exo): the agent predicts its own future states with a minimal ego model, and these predictions condition a learned model of the agent-environment interaction. (c) \ours achieves a higher average success rate on the OGBench \cubeenv and \sceneenv tasks with a much smaller predictor. (d) Its analytical ego model lets \ours adapt to changes in the agent, such as the controller gains and the control frequency, without retraining.}
\label{fig:teaser}
\end{center}
}]
\begin{abstract}
\blfootnote{$^*$Work done during an internship at AMI Labs.}%
World models learn system dynamics from observation, typically by training large networks to predict future states from the current state and actions. Most natural systems, however, split into an agent (ego) and the environment (exo) it acts on, such as a robot arm manipulating objects on a table. The full system may be high-dimensional and noisy, but the agent itself is low-dimensional and well defined, and its motion follows well-known deterministic equations. As such, learning the agent's dynamics from data spends capacity on a solved problem. We, therefore, propose \ours, a world model in which the agent predicts its own future states with a minimal analytical ego model, and these predictions condition a learned model that captures the agent-environment interaction. We show that this reduces the complexity of the dynamics the overall model must learn, so it needs significantly fewer parameters. In fact, on the OGBench \cubeenv and \sceneenv robotic tasks, \ours outperforms established baselines by 13 percentage points with roughly a third of their predictor parameters. Beyond saving compute, its ego model lets \ours adapt to changes in the agent, such as controller gains and frequencies, with minimal performance drop.

\noindent Project Page: \href{https://raktimgg.github.io/egoexowm-website/}{raktimgg.github.io/egoexowm-website}
\end{abstract}

\section{Introduction}
\label{sec:introduction}
Physical systems are continuous, high-dimensional, and noisy, and controlling them has long meant modeling their dynamics. Classical control literature did so analytically, but only for the parts that admit clean models, such as a robot in a manipulation setting. The rest of a scene resists this treatment: object states are hard to accurately measure, and modeling contact-rich interactions is difficult. World models~\cite{lecun2022path, ha2018world} sidestep these difficulties by learning dynamics directly from observations. They encode observations into states and learn to predict the future state given actions. This recipe has captured complex dynamics (\eg,~\cite{goswami2026world}) and shown great promise for control~\cite{goswami2026unifying, zhou2024dino}.

Yet most systems are not uniformly complex. They usually contain at least one subsystem that is low-dimensional, well defined, and easy to model, and causality usually flows from this subsystem to the rest. A self-driving car, for example, follows well-understood dynamics, while the road around it is complex and often multi-modal~\cite{sobal2022separating}. Similarly, a robot driven by a policy or a teleoperator follows well-understood dynamics and acts on its environment.
Existing world models (\eg,~\cite{zhou2024dino, maes2026leworldmodel, qiu2026ad}) ignore this structure and learn the dynamics of the simple ``agent'' and the complex ``environment'' within the same network. They spend capacity rediscovering dynamics that are already known, and must also infer the agent's constraints from data. Consider a robot arm pushing a cube. To predict how a joint command moves the cube, the network must learn (1) the robot's physical model, \ie, its links and joints; (2) its dynamics, \ie, how it responds to joint commands; (3) the forward kinematics from joints to end-effector pose; and (4) how the end effector moves the cube. Only the last is genuinely unknown; the first three have well-established analytical solutions, so learning them is unnecessary.

We build on this observation with \ours (\cref{fig:teaser}), a world model that factorizes agent (ego) and environment (exo) dynamics. As in classical control~\cite{lynch2017modern}, the agent state is its internal configuration, \eg, a robot's joint angles and velocities, or a vehicle's position, heading, and speed. An analytical ego model rolls this state forward to produce the agent's \emph{intended} future states, so called because this intended motion ignores contact with the environment. It steps at every control step rather than at the temporal stride of several steps used by learned world models (\eg, five in LeWM~\cite{maes2026leworldmodel}). Although we use analytical equations in this work, a small, separately learned network could serve the same role as well.

For the environment dynamics, we follow the Joint-Embedding Predictive Architecture (JEPA)~\cite{assran2025v} and encode images into latent states with a vision encoder. A learned interaction model then predicts the environment and agent states one temporal stride ahead, conditioned on the intended agent states over that stride. Following prior work~\cite{zhou2024dino, maes2026leworldmodel}, we solve control tasks using \ours as the transition model in a model predictive control (MPC) setting. On simulated and real-world tasks, \ours outperforms existing world models with a fraction of their trained predictor parameters. On OGBench \cubeenv and \sceneenv~\cite{park2025ogbench}, it beats the strongest baseline by 13 percentage points on average with a third of its predictor parameters, and it solves 71\% of a simulated bird's-eye-view (BEV) navigation task~\cite{highwayenv}, far above the baselines. It also adapts to changes in the agent, such as its low-level controller parameters, with minimal performance drop.

In summary, we introduce \ours, a world model that separates known agent dynamics from learned agent-environment interactions, which improves parameter efficiency and robustness to changes in the agent. We motivate each component, verify its role experimentally, and evaluate the framework on simulated robotic and navigation benchmarks and real-world robots.

\section{Related Work}
The idea of world models dates back several decades~\cite{bryson2018applied}, with roots in biology, where animals are believed to maintain internal models of themselves~\cite{wolpert1995internal}. Deep learning has since made it possible to learn complex world models directly from data~\cite{lecun2022path, ha2018world}. In general, a world model derives a state from observations and learns how this state evolves under applied actions. Since vision is one of the most common and readily available data sources, world models are often learned from visual observations~\cite{hafner2025training, assran2025v, zhou2024dino}. A comprehensive review of world models is beyond our scope, so we refer readers to existing surveys~\cite{ding2025understanding, zidan2026world}. 

One school of thought in world models, which we build on, is the JEPA~\cite{assran2023self, bardes2024v, assran2025v}, in which the states are the latent embeddings of an encoder.
DINO-WM~\cite{zhou2024dino}, a popular JEPA-based world model, encodes images with a frozen DINOv2~\cite{oquab2023dinov2} encoder and learns to predict future latent states conditioned on actions. It solves control tasks by planning with an MPC. Subsequent works have extended this approach to more complex settings, such as navigation~\cite{bar2025navigation}, whole-body control~\cite{bai2026whole}, and dexterous manipulation~\cite{goswami2026world}. Hierarchical frameworks~\cite{zhang2026hierarchical, zhang2026h, goswami2026unifying} have also been proposed to improve both world modeling and task control. 

Frozen encoders, however, are trained for general purposes and may emphasize parts of the scene that matter little for the dynamics. Training the encoder end to end fixes this but, since the JEPA objective operates in latent space, it risks representation collapse~\cite{assran2023self}. LeWM~\cite{maes2026leworldmodel} prevents collapse with the SIGReg~\cite{balestriero2025lejepa} loss, which keeps the encoder outputs close to an isotropic Gaussian, and AD-WM~\cite{qiu2026ad} adds inverse-dynamics and mutual-information regularization on top of LeWM to improve planning. All these models, however, learn the agent's dynamics jointly with the environment's; \ours separates the two.

The idea of separating the agent from the environment has been explored in model-based reinforcement learning~\cite{wang2026ego, li2025vehicle}, where the models are learned primarily to train policies, but rarely for world models that purely model the dynamics. An early example in world models, \cite{sobal2022separating}, introduced a simpler version of agent-environment separation for self-driving and compared different configurations of the decoupling. We formulate the problem more broadly, propose a general framework, evaluate it on several benchmarks, and identify the benefits of the separation and the components that drive its success.

\section{\ours}
\noindent\textbf{Problem statement.}
Consider an agent, \eg, a robot, operating in an environment. The agent's internal state $r_k$ is directly measurable at time step $k$, whereas the rest of the system, such as the poses of movable objects, is hard to measure accurately. We therefore also observe an image $I_k \in \mathbb{R}^{H \times W \times 3}$ and encode it into a latent environment state $e_k$ with a vision encoder. Existing world models merge the two into a single state $s_k \in \mathbb{R}^D$, or drop $r_k$ altogether, and learn function $f: \mathbb{R}^{D} \times \mathbb{R}^{A \times \mathcal{K}} \to \mathbb{R}^D$ that maps $s_k$ and the actions $a_{k\to k+\mathcal{K}} = \{a_k, \dots, a_{k+\mathcal{K}-1}\}$ to future state $s_{k+\mathcal{K}}$. 

We instead seek to decompose $f$ into an ego model $f_r$ of the agent and an environment interaction model $f_e$, such that $s_{k+\mathcal{K}} = f_e\big(s_k, f_r(r_k, a_{k\to k+\mathcal{K}})\big)$. We train on ``play'' data without rewards or goals, and at evaluation, given the current observation $I_0$ and a target image $I_g$, we seek actions $a_{0\to T}$ that reach the state shown in $I_g$ within $T$ steps. 

\begin{figure}[t]
\centering
\includegraphics[width=\columnwidth, trim=0 0 0 10, clip]{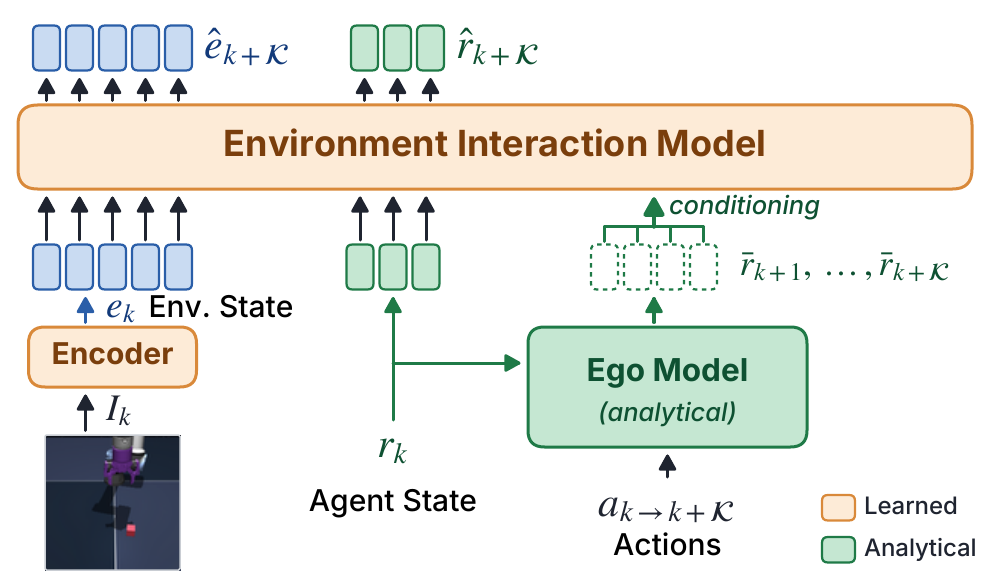}
\caption{\textbf{\ours.} The analytical ego model rolls the actions $a_{k\to k+\mathcal{K}}$ forward from $r_k$ to intended agent states, which condition the environment interaction model to predict $\hat{e}_{k+\mathcal{K}}$ and $\hat{r}_{k+\mathcal{K}}$.}
\label{fig:method}
\vspace*{-0.2cm}
\end{figure}

\vspace{1.2mm}
\noindent\textbf{Method overview (\cref{fig:method}).}
The ego model $f_r$ rolls the agent forward from its measured state $r_k$ under the actions $a_{k\to k+\mathcal{K}}$ to output the intended states $\bar{r}_{k+1}, \dots, \bar{r}_{k+\mathcal{K}}$ (\cref{sec:ego_model}). Conditioned on $\bar{\mathbf{r}}_{k\to k+\mathcal{K}} = \{r_k, \bar{r}_{k+1}, \dots, \bar{r}_{k+\mathcal{K}}\}$, the interaction model $f_e$ maps the current state $s_k = e_k \oplus r_k$, the concatenation of the image encoding $e_k$ and $r_k$, to the future state $\hat{s}_{k+\mathcal{K}}$ (\cref{sec:interaction_model}). We train the model with prediction and regularization losses (\cref{sec:losses}) and plan with MPC at test time (\cref{sec:planning}).

\subsection{Agent's Ego Model}
\label{sec:ego_model}
\noindent\textbf{Ego model for robots.} We model the robot with its well-understood, deterministic analytical dynamics~\cite{lynch2017modern}. Its ego state $r_k = \{q_k, \dot{q}_k, g_k, \dot{g}_k\}$ comprises the joint angles $q_k$ and velocities $\dot{q}_k$, and the gripper opening $g_k \in [0, 1]$ and its velocity $\dot{g}_k$. The action $a_k$ and the current joint state determine a joint target $q^*_k$ and a gripper target $g^*_k$, either directly for joint-space actions or, for end-effector actions, by inverse kinematics on the commanded end-effector pose. We split each control step into $n$ substeps of length $\delta t$ with $q^*_k$ held fixed; starting from $q_k^{(0)} = q_k$ and $\dot{q}_k^{(0)} = \dot{q}_k$, at each substep $j \in \{0, \dots, n-1\}$ the robot obeys the equation,
\begin{equation}
M(q_k^{(j)})\,\ddot{q}_k^{(j)} + C(q_k^{(j)}, \dot{q}_k^{(j)})\,\dot{q}_k^{(j)} + G(q_k^{(j)}) = \tau_k^{(j)},
\label{eq:dynamics}
\end{equation}
where $M(q_k^{(j)})$ is the mass matrix, $C(q_k^{(j)}, \dot{q}_k^{(j)})\dot{q}_k^{(j)}$ the Coriolis and centrifugal forces, $G(q_k^{(j)})$ the gravity torques, and $\tau_k^{(j)}$ the control torques. With a proportional-derivative (PD) law, we apply $\tau_k^{(j)} = K_p (q^*_k - q_k^{(j)}) - K_v \dot{q}_k^{(j)}$, with stiffness and damping gains $K_p$ and $K_v$. We solve \cref{eq:dynamics} for $\ddot{q}_k^{(j)}$ and integrate it over each substep; after $n$ substeps, $(\bar{q}_{k+1}, \dot{\bar{q}}_{k+1}) = (q_k^{(n)}, \dot{q}_k^{(n)})$. The gripper follows a second-order servo toward $g^*_k$, integrated over the same substeps.

\vspace{1.2mm}
\noindent\textbf{Ego model for BEV navigation.} For a car in BEV navigation, the ego state $r_k = \{x_k, y_k, \psi_k, v_k\}$ is its 2D position, heading, and speed, and the action $a_k = \{\alpha_k, \delta_k\}$ is an acceleration and a front-wheel steering angle. We roll the state forward with the kinematic bicycle model~\cite{rajamani2006vehicle}, holding both commands fixed over the control step and, like the robot, integrating it over $n$ substeps of length $\delta t$.

Further details for both agents are in the supplementary material. Together, these steps map $(\bar{r}_k, a_k)$ to $\bar{r}_{k+1}$; starting from $\bar{r}_k = r_k$ and applying this map recursively to the actions $a_k, \dots, a_{k+\mathcal{K}-1}$ yields the intended states $\bar{r}_{k+1}, \dots, \bar{r}_{k+\mathcal{K}}$. We call them \emph{intended} because the ego model ignores contact with the environment, so they describe how the agent would move in free space. Unlike existing world models (\eg,~\cite{maes2026leworldmodel, zhou2024dino, qiu2026ad}), which predict the state directly at a stride of $\mathcal{K}$ steps, our ego model integrates every control step.

\subsection{Environment Interaction Predictor}
\label{sec:interaction_model}

The environment interaction model $f_e$ maps $r_k$ and $e_k$ from step $k$ to $k+\mathcal{K}$, conditioned on the intended states. As in prior work~\cite{maes2026leworldmodel, goswami2026world}, $e_k$ is the output of a vision encoder applied to $I_k$. Depending on the task complexity (\cref{sec:experiments}), we use a CLS-token model, with an encoder trained from scratch and a single CLS token per frame as in LeWM~\cite{maes2026leworldmodel}, or a patch-token model, with a frozen encoder and patch-level features as in DexWM~\cite{goswami2026world}. With multiple cameras, the patch tokens of all views are concatenated, each marked with a learned view embedding. In the CLS-token model, each frame is one token $[e_k; r_k]$ and the conditioning enters through AdaLN~\cite{maes2026leworldmodel}; in the patch-token model, each frame adds an agent-state token and a conditioning token to its patch tokens~\cite{assran2025v} (details in supplementary material).

Instead of conditioning on the intended agent states $\bar{\mathbf{r}}_{k\to k+\mathcal{K}} = \{r_k, \bar{r}_{k+1}, \dots, \bar{r}_{k+\mathcal{K}}\}$ directly, we express them as keypoints, which works better (\cref{sec:ablations}). For robots, forward kinematics gives the 3D positions of $p$ keypoints (one per joint, plus the base and the gripper's pinch point). They are in the camera frame for single-camera setups (OGBench) and in the robot's base frame for multi-camera ones (DROID~\cite{khazatsky2024droid} and our real robot). We also add the wrist-rotation angle and the gripper opening to this. For BEV navigation, we use the image coordinates of the four corners of the car's bounding box, its heading as $(\cos\psi, \sin\psi)$, and its speed. Each feature is standardized with its training-set mean and standard deviation, which gives $\bar{\mathbf{r}}^{\mathrm{kp}}_{k\to k+\mathcal{K}}$.

\begin{figure}[t]
\centering
\includegraphics[width=.95\columnwidth]{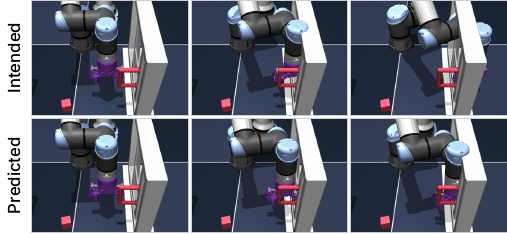}
\caption{\textbf{Intended vs.\ predicted agent states.} The arm is commanded to go to the right, into the window (white frame with the red handle). The intended gripper passes through the window, but the predicted one stops at it. Frames are rendered in the simulator from agent states, with the viewpoint moved for visualization.}
\label{fig:qual_contact}
\vspace*{-0.4cm}
\end{figure}

The state $s_k = e_k \oplus r_k$ concatenates the two along the feature dimension for CLS tokens and along the token dimension for patch features, after projecting $r_k$ and the patches to the predictor's width. Following~\cite{qiu2026ad}, $f_e$ is residual, with a learned predictor $\Delta f_e$ that outputs the change of $s_k$ over the $\mathcal{K}$ steps,
\begin{equation}
\begin{split}
\hat{s}_{k+\mathcal{K}} = f_e\big(s_k, \bar{\mathbf{r}}^{\mathrm{kp}}_{k\to k+\mathcal{K}}\big)
= s_k + \Delta f_e\big(s_k, \bar{\mathbf{r}}^{\mathrm{kp}}_{k\to k+\mathcal{K}}\big)
\end{split}
\label{eq:interaction}
\end{equation}
where $\Delta f_e$ is a causal transformer and $\hat{s}_{k+\mathcal{K}}$ contains $\hat{r}_{k+\mathcal{K}}$ and $\hat{e}_{k+\mathcal{K}}$.
One could use the intended state $\bar{r}_{k+\mathcal{K}}$ directly as $\hat{r}_{k+\mathcal{K}}$, but it ignores contact with the environment (\cref{sec:ego_model}). Predicting the agent state with $f_e$ instead lets the model correct the agent's motion when it interacts with the environment, \eg, when the gripper is blocked by an obstacle (\cref{fig:qual_contact}; details in \cref{sec:qualitative}).

At inference, \eg, during planning, \ours predicts several steps ahead by feeding its own prediction $\hat{s}_{k+\mathcal{K}}$ back as the input for the next step, with the ego model now starting from the predicted agent state $\hat{r}_{k+\mathcal{K}}$. Repeating this gives $\hat{s}_{k+2\mathcal{K}}$, $\hat{s}_{k+3\mathcal{K}}$, and so on. \Cref{alg:step} summarizes one prediction step.

\subsection{Training Losses}
\label{sec:losses}
Our main objective is a teacher-forced one-step prediction loss on both the environment and agent states,
\begin{equation}
\mathcal{L}_{\text{tf}} = d\big(\hat{e}_{k+\mathcal{K}}, e_{k+\mathcal{K}}\big) + \lambda_r \big\lVert \hat{r}_{k+\mathcal{K}} - r_{k+\mathcal{K}} \big\rVert_2^2,
\label{eq:loss_pred}
\end{equation}
averaged over all frames of the training window, where $d$ is the squared $\ell_2$ distance for CLS-token states and the $\ell_1$ distance for patch features, and $\lambda_r$ balances the two terms.

\begin{algorithm}[t]
\caption{Pseudo-code for one prediction step of \ours, from $k$ to $k+\mathcal{K}$. The analytical ego model's intended states condition the learned interaction model, which predicts the state change.}
\vspace*{-0.4cm}
\label{alg:step}
\begin{tcolorbox}[colback=codebg, colframe=codebg, arc=5pt, outer arc=5pt, boxrule=0pt,
  left=2pt, right=2pt, top=2pt, bottom=2pt, before skip=2pt, after skip=0pt]
\begin{lstlisting}[style=pythonstyle]
def EgoExoWM(obs, agent, actions):
  """
  obs: images up to step k
  agent: agent states r up to step k
  actions: actions a_k .. a_{k+K-1}
  """
  # ego model (analytical)
  r_bar = [agent[-1]]  # start from r_k
  for i in range(K):  # control steps
    r = r_bar[-1]
    u = get_target(r, actions[i])
    for j in range(n):  # substeps
      dr = dynamics(r, u)  # analytical
      r = update(r, dt, dr)  # integrate
    r_bar.append(r)
  cond = keypoints(r_bar)

  # interaction model (learned)
  s = combine(encoder(obs), agent)
  delta = predictor(s, embed(cond))
  return s[-1] + delta[-1]  # s_{k+K}
\end{lstlisting}
\end{tcolorbox}
\vspace*{-0.2cm}
\end{algorithm}

To further improve performance, we add the two action-recovery losses of AD-WM~\cite{qiu2026ad},
\begin{align}
\mathcal{L}_{\text{inv}} &= \big\lVert h(s_k, \hat{s}_{k+\mathcal{K}}) - \mathbf{a}_k \big\rVert_2^2, \\
\mathcal{L}_{\text{MI}} &= \tfrac{1}{2}\big\lVert \tilde{\mathbf{a}}_k - \mu(s_k, \hat{s}_{k+\mathcal{K}}) \big\rVert_2^2 + \tfrac{\beta}{2}\big\lVert \mu(s_k, \hat{s}_{k+\mathcal{K}}) \big\rVert_2^2,
\end{align}
where $\mathbf{a}_k = (a_k, \dots, a_{k+\mathcal{K}-1})$ is the executed action block, $\tilde{\mathbf{a}}_k$ its batch-standardized version, $h$ and $\mu$ two heads that predict them, and $\beta$ a regularization weight. Since our model has no latent actions, both heads predict the raw actions, unlike in AD-WM.

When the encoder is trained, as in the CLS-token model, we also apply SIGReg ($\mathcal{L}_{\text{SIG}}$)~\cite{maes2026leworldmodel} to the environment states, which keeps their distribution close to an isotropic Gaussian and prevents collapse. On DROID and the navigation task, we follow~\cite{assran2025v} and add a rollout loss $\mathcal{L}_{\text{roll}}$, which feeds the predictions back autoregressively and compares with the observed states using the terms of \cref{eq:loss_pred}, over two predictions on DROID and five on navigation. The total loss is
\begin{equation}
\mathcal{L} = \mathcal{L}_{\text{tf}} + \lambda_{\text{inv}} \mathcal{L}_{\text{inv}} + \lambda_{\text{MI}} \mathcal{L}_{\text{MI}} + \lambda_{\text{SIG}} \mathcal{L}_{\text{SIG}} + \lambda_{\text{roll}} \mathcal{L}_{\text{roll}},
\label{eq:loss_total}
\end{equation}
where the weights $\lambda$ balance the terms, with $\lambda_{\text{roll}} = 0$ on OGBench and $\lambda_{\text{SIG}} = 0$ for the frozen-encoder DROID model; the other values are in the supplementary material.

\begin{figure*}[t]
\centering
\includegraphics[width=.9\textwidth, trim=0 0 0 0, clip]{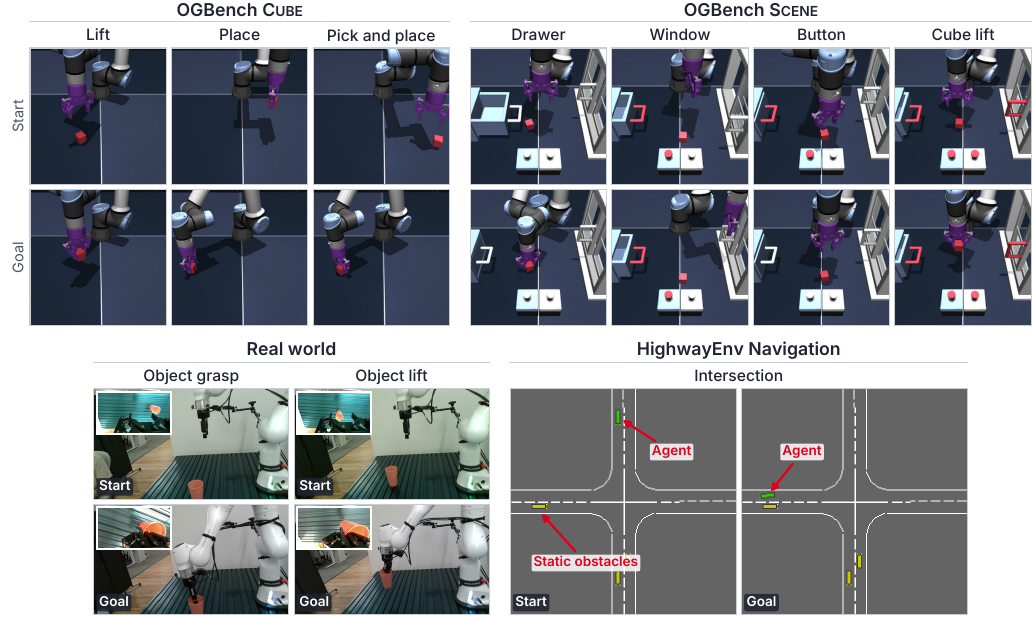}
\caption{\textbf{Example tasks.} Start and goal images for the OGBench~\cite{park2025ogbench} \cubeenv and \sceneenv tasks, the real-world robot tasks, and the HighwayEnv~\cite{highwayenv} navigation task. Given the start observation and the goal image, the planner must find actions that reach the goal. The real-world images show the exterior camera with the wrist camera inset; both views are used in the observation and the goal.}
\label{fig:tasks}
\vspace*{-0.3cm}
\end{figure*}

\subsection{MPC-based Planning}
\label{sec:planning}
Following prior work~\cite{zhou2024dino, goswami2026world}, we solve control tasks with MPC, using \ours as the transition model. A candidate action sequence $a_{0\to T}$ is rolled out from the start state and scored by the distance between the final predicted environment state and the encoding $e_g$ of the goal image $I_g$,
$c(a_{0\to T}) = d\big(\hat{e}_{T}, e_g\big),$
where $d$ is the squared $\ell_2$ on OGBench and navigation, $\ell_1$ on the real robot. We minimize this cost with the cross-entropy method (CEM), which repeatedly samples action sequences from a Gaussian and refits it to the lowest-cost samples (details in the supplementary material). The Gaussian starts with zero mean in the normalized action space, except on OGBench pick-and-place, where we initialize it with a goal-conditioned diffusion policy (DP)~\cite{chi2025diffusion}, and on the real-world lift task, where we use a scripted motion that lowers the gripper to the table (this is independent of the target object's location), closes it, and lifts it slightly. On the real robot and in navigation, each action is held over a block of $\mathcal{K}$ control steps. Using MPC as in prior work~\cite{goswami2026world}, we execute the first block, observe, and replan. On the real robot, the new plan covers the remaining actions; in navigation, it keeps a fixed-length horizon. On OGBench, we execute the plan open loop.

\section{Experiments}
\label{sec:experiments}
In this section, we answer four questions:
(a) How does \ours compare with established world models on manipulation and navigation tasks?
(b) How does separating the agent from the environment benefit world modeling?
(c) Can \ours be used on real robots?
(d) Which components of the framework are crucial to its success?

\subsection{Implementation Details}
\label{sec:impl}
We summarize the main implementation choices here; the supplementary material gives the complete specification.

\vspace{1.2mm}
\noindent\textbf{Benchmarks.}
We evaluate \ours on simulated manipulation and navigation benchmarks and on a real robot (\cref{fig:tasks}). For manipulation, following~\cite{maes2026leworldmodel}, we train a separate CLS-token model on each of the \cubeenv and \sceneenv environments of OGBench~\cite{park2025ogbench}. Each has 10{,}000 expert episodes of 200 steps (2M frames), rendered at $224\times224$ from a front camera. We evaluate on lift, place, and pick-and-place in \cubeenv, and on opening or closing the drawer and the window, pressing a button, and lifting the cube in \sceneenv. For navigation, we use a BEV driving task at a road intersection built on HighwayEnv~\cite{highwayenv}, in which a car must reach the target shown in the goal image while staying on the road and avoiding objects (which remain static within each episode). We train a CLS-token model on 20{,}000 episodes (1.55M frames) rendered top-down at $224\times224$. For the real-world object grasp and object lift tasks, we use a Franka Panda robot in a setup similar to DROID~\cite{khazatsky2024droid} and train the patch-token model on the DROID dataset.

\begin{table*}[t]
\centering
\small
\setlength{\tabcolsep}{3.5pt}
\begin{tabular}{lc|ccc|cccc|c}
\toprule
& Predictor & \multicolumn{3}{c|}{OGBench \cubeenv} & \multicolumn{4}{c|}{OGBench \sceneenv} & \\
Method & (\cubeenv / \sceneenv) & Lift & Place & Pick and place & Drawer & Window & Button & Cube lift & Average \\
\midrule
DINO-WM~\cite{zhou2024dino} & 19.89M & 0.00{\scriptsize$\pm$0.00} & \cellcolor{gray!15}\textbf{0.65}{\scriptsize$\pm$0.02} & 0.32{\scriptsize$\pm$0.02} & 0.34{\scriptsize$\pm$0.03} & 0.08{\scriptsize$\pm$0.03} & 0.01{\scriptsize$\pm$0.01} & 0.00{\scriptsize$\pm$0.00} & 0.20{\scriptsize$\pm$0.01} \\
LeWM~\cite{maes2026leworldmodel} & 11.58M & 0.02{\scriptsize$\pm$0.02} & 0.43{\scriptsize$\pm$0.02} & 0.42{\scriptsize$\pm$0.04} & 0.45{\scriptsize$\pm$0.02} & 0.37{\scriptsize$\pm$0.04} & 0.50{\scriptsize$\pm$0.02} & 0.00{\scriptsize$\pm$0.00} & 0.31{\scriptsize$\pm$0.00} \\
INTACT~\cite{sun2026intact} & 11.58M & 0.03{\scriptsize$\pm$0.01} & 0.39{\scriptsize$\pm$0.04} & 0.53{\scriptsize$\pm$0.03} & 0.54{\scriptsize$\pm$0.02} & 0.53{\scriptsize$\pm$0.03} & \cellcolor{gray!15}\textbf{0.65}{\scriptsize$\pm$0.03} & 0.00{\scriptsize$\pm$0.00} & 0.38{\scriptsize$\pm$0.02} \\
AD-WM~\cite{qiu2026ad} & 11.58M & 0.35{\scriptsize$\pm$0.03} & 0.64{\scriptsize$\pm$0.01} & 0.62{\scriptsize$\pm$0.02} & \cellcolor{gray!15}\textbf{0.56}{\scriptsize$\pm$0.02} & 0.41{\scriptsize$\pm$0.06} & 0.39{\scriptsize$\pm$0.03} & 0.00{\scriptsize$\pm$0.00} & 0.42{\scriptsize$\pm$0.02} \\
\midrule
\ours (ours) & 2.02M / 6.30M & \cellcolor{gray!15}\textbf{0.89}{\scriptsize$\pm$0.03} & \cellcolor{gray!15}\textbf{0.65}{\scriptsize$\pm$0.01} & \cellcolor{gray!15}\textbf{0.85}{\scriptsize$\pm$0.01} & 0.53{\scriptsize$\pm$0.03} & \cellcolor{gray!15}\textbf{0.60}{\scriptsize$\pm$0.05} & 0.09{\scriptsize$\pm$0.05} & \cellcolor{gray!15}\textbf{0.26}{\scriptsize$\pm$0.04} & \cellcolor{gray!15}\textbf{0.55}{\scriptsize$\pm$0.01} \\
\bottomrule
\end{tabular}
\caption{\textbf{Results on OGBench \cubeenv and \sceneenv.} Success rate on 100 test episodes per task, mean\,$\pm$\,std over 5 planning seeds. \ours uses a 2.02M predictor on \cubeenv and a 6.30M predictor on \sceneenv. Planning on the longer pick-and-place task starts from the predicted actions of a diffusion policy, which alone succeeds on \textbf{63\%} of the tasks; \ours refines its actions and reaches \textbf{85\%}.}
\label{tab:ogbench_res}
\vspace*{-0.2cm}
\end{table*}

\vspace{1.2mm}
\noindent\textbf{Training.}
For the CLS-token model, we train the ViT-tiny encoder jointly with the predictor on windows of four frames, $\mathcal{K}=5$ control steps apart, in which every frame after the first is predicted causally from all frames before it, \ie, the second from the first, the third from the first two, and so on. The predictor has depth 3 and width 96 on \cubeenv (2.0M parameters) and width 192 on \sceneenv (6.3M). HighwayEnv uses the predictor of \cubeenv on six-frame windows with $\mathcal{K}=10$ and adds the rollout loss (\cref{sec:losses}). For the patch-token model, the encoder is a frozen V-JEPA~2.1 ViT-g~\cite{mur2026v}, the predictor follows V-JEPA~2-AC (depth 24, width 1024)~\cite{assran2025v}, and each clip has six frames, $\mathcal{K}=10$ control steps apart, predicted in the same way.

\vspace{1.2mm}
\noindent\textbf{Baselines.}
On OGBench and HighwayEnv, we compare \ours with four established world model baselines: \textbf{DINO-WM}~\cite{zhou2024dino} predicts frozen DINOv2 patch features conditioned on actions and proprioception; \textbf{LeWM}~\cite{maes2026leworldmodel} is a JEPA world model trained from pixels with SIGReg to prevent collapse; \textbf{INTACT}~\cite{sun2026intact} learns a latent world model jointly with an actor; and \textbf{AD-WM}~\cite{qiu2026ad} extends LeWM with residual prediction and action-recovery heads. For the real-world tasks, we implement two baselines with the same frozen V-JEPA~2.1 encoder, camera views, DROID data and training schedule as \ours. \textbf{AD-WM$^*$} follows the design of AD-WM~\cite{qiu2026ad}, and \textbf{V-JEPA~2.1-AC$^*$} the action-conditioned predictor of V-JEPA~2-AC~\cite{assran2025v}, both with the V-JEPA~2.1 encoder~\cite{mur2026v}, both camera views, and our prediction horizon. All baselines per task are retrained on the same data and use the same planner as \ours.

\begin{table}[t]
\centering
\small
\begin{tabular*}{0.75\columnwidth}{@{\extracolsep{\fill}}lc}
\toprule
Method & Success \\
\midrule
DINO-WM~\cite{zhou2024dino} & 0.00{\scriptsize$\pm$0.00} \\
LeWM~\cite{maes2026leworldmodel} & 0.00{\scriptsize$\pm$0.00} \\
INTACT~\cite{sun2026intact} & 0.01{\scriptsize$\pm$0.01} \\
AD-WM~\cite{qiu2026ad} & 0.00{\scriptsize$\pm$0.00} \\
\midrule
\ours (w/o agent) & 0.15{\scriptsize$\pm$0.04} \\
\ours (ours) & \cellcolor{gray!15}\textbf{0.71}{\scriptsize$\pm$0.02} \\
\bottomrule
\end{tabular*}
\caption{\textbf{Planning success on HighwayEnv~\cite{highwayenv}.} Success rate on 100 intersection tasks, mean\,$\pm$\,std over 5 planning seeds. \ours (w/o agent) doesn't have an agent ego model and is conditioned on the raw actions directly instead of the intended states.}
\label{tab:highway}
\end{table}

\begin{table*}[t]
\centering
\small
\setlength{\tabcolsep}{5pt}
\begin{tabular}{l|cccc|cccc}
\toprule
& \multicolumn{4}{c|}{Controller gains ($\times \alpha$)} & \multicolumn{4}{c}{Control frequency} \\
Method & 0.5 & 1 (train) & 2 & 4 & 10\,Hz & 15\,Hz & 20\,Hz (train) & 25\,Hz \\
\midrule
LeWM~\cite{maes2026leworldmodel} & 0.02{\scriptsize$\pm$0.01} & 0.02{\scriptsize$\pm$0.02} & 0.02{\scriptsize$\pm$0.01} & 0.02{\scriptsize$\pm$0.01} & 0.03{\scriptsize$\pm$0.01} & 0.02{\scriptsize$\pm$0.01} & 0.02{\scriptsize$\pm$0.02} & 0.01{\scriptsize$\pm$0.01} \\
INTACT~\cite{sun2026intact} & 0.01{\scriptsize$\pm$0.01} & 0.03{\scriptsize$\pm$0.01} & 0.06{\scriptsize$\pm$0.03} & 0.07{\scriptsize$\pm$0.01} & 0.08{\scriptsize$\pm$0.02} & 0.06{\scriptsize$\pm$0.02} & 0.03{\scriptsize$\pm$0.01} & 0.01{\scriptsize$\pm$0.01} \\
AD-WM~\cite{qiu2026ad} & 0.14{\scriptsize$\pm$0.02} & 0.35{\scriptsize$\pm$0.03} & 0.48{\scriptsize$\pm$0.03} & 0.42{\scriptsize$\pm$0.05} & 0.27{\scriptsize$\pm$0.01} & 0.41{\scriptsize$\pm$0.04} & 0.35{\scriptsize$\pm$0.03} & 0.18{\scriptsize$\pm$0.02} \\
\midrule
\ours (ours) & \cellcolor{gray!15}\textbf{0.85}{\scriptsize$\pm$0.04} & \cellcolor{gray!15}\textbf{0.89}{\scriptsize$\pm$0.03} & \cellcolor{gray!15}\textbf{0.87}{\scriptsize$\pm$0.02} & \cellcolor{gray!15}\textbf{0.82}{\scriptsize$\pm$0.02} & \cellcolor{gray!15}\textbf{0.86}{\scriptsize$\pm$0.04} & \cellcolor{gray!15}\textbf{0.91}{\scriptsize$\pm$0.02} & \cellcolor{gray!15}\textbf{0.89}{\scriptsize$\pm$0.03} & \cellcolor{gray!15}\textbf{0.84}{\scriptsize$\pm$0.02} \\
\bottomrule
\end{tabular}
\caption{\textbf{Robustness to changes to the agent} (OGBench \cubeenv lift, 100 tasks, mean\,$\pm$\,std over 5 planning seeds). At test time, the robot's controller is changed: its stiffness gains are scaled by $\alpha$ (damping by $\sqrt{\alpha}$), or its control frequency is changed from the 20\,Hz used in training. \ours's analytical ego model allows this change, without retraining.}
\label{tab:robustness}
\vspace*{-0.2cm}
\end{table*}

\subsection{Comparison with Existing World Models}
\Cref{tab:ogbench_res} compares \ours with the baselines on OGBench, together with their predictor sizes. Averaged over the seven tasks, \ours reaches a success rate of 55\%, 13 points above the strongest baseline, AD-WM, with a predictor of about a sixth of AD-WM's size on \cubeenv and about half on \sceneenv. The gains are largest on the tasks that require precise handling of the object, namely, lift on \cubeenv and cube lift on \sceneenv, where \ours exceeds the next best method by 54 and 26 percentage points, respectively.
On the longer pick-and-place task (60 steps), CEM starts from an action sequence predicted by a goal-conditioned DP~\cite{chi2025diffusion} (\cref{sec:planning}), which alone succeeds on \textbf{63\%} of the episodes. Planning with the baselines lowers this rate, while \ours raises it to 85\%. Notably, all other OGBench tasks start from a zero-mean Gaussian.

\begin{figure}[t]
\centering
\includegraphics[width=.9\columnwidth]{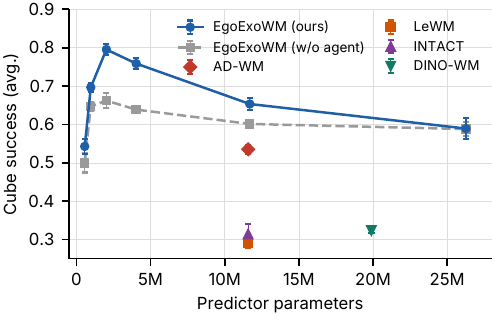}
\caption{\textbf{Predictor size vs.\ performance on OGBench \cubeenv.} Average success over the three \cubeenv tasks (mean\,$\pm$\,std over 5 planning seeds) as the predictor is scaled. All models share the same encoder; \ours (w/o agent) is conditioned on raw actions instead of the intended states. Baselines shown for reference.}
\label{fig:params_cube}
\vspace*{-0.3cm}
\end{figure}

Similarly, on HighwayEnv (\cref{tab:highway}), \ours outperforms all baselines by large margins. To isolate the benefit of the ego model, we also evaluate \ours (w/o agent), which receives the same states as \ours but conditions its predictor directly on the actions. It succeeds on only 15\% of the tasks, far below the 71\% of \ours.

\subsection{Ego-Exo Separation Benefits}
\noindent\textbf{Performance vs.\ compute.}
As discussed in \cref{sec:introduction}, separating the ego model from the interaction model should let a smaller predictor reach the same performance. To test this, we scale the predictor on \cubeenv from depth 1 to 8, with a width of 32 times the depth and the heads and MLP width scaled with it (0.56M to 26.3M parameters, listed in the supplementary material). We compare with \ours (w/o agent), which keeps every setting, including the agent state, but is conditioned on the raw actions instead of the intended states, so its predictor must learn the agent's dynamics itself. As \cref{fig:params_cube} shows, \ours improves with size, peaks at 2M parameters, and then declines gradually, possibly due to overfitting on training data. It stays above \ours (w/o agent) and the baselines at almost every size. With only 0.56M parameters, \ours already matches AD-WM, whose predictor is about 20 times larger.

\begin{figure}[t]
\centering
\includegraphics[width=0.495\columnwidth]{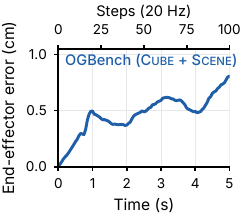}\hfill
\includegraphics[width=0.495\columnwidth]{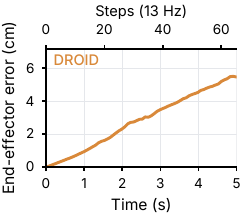}
\caption{\textbf{Ego model accuracy.} Median end-effector error of the ego model, rolled out open loop with the recorded actions, on OGBench and DROID.}
\label{fig:ego_accuracy}
\end{figure}

\begin{figure}[t]
\centering
\includegraphics[width=.9\columnwidth]{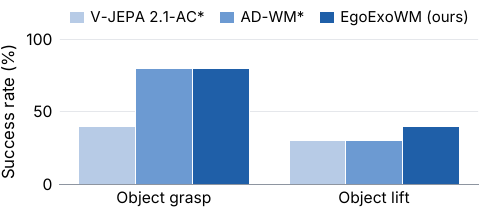}
\caption{\textbf{Real-world planning on the Franka robot} shows that \ours can be applied to real-world tasks like grasp and lift.}
\label{fig:realworld}
\end{figure}

\begin{figure*}[t]
\centering
\includegraphics[width=\textwidth]{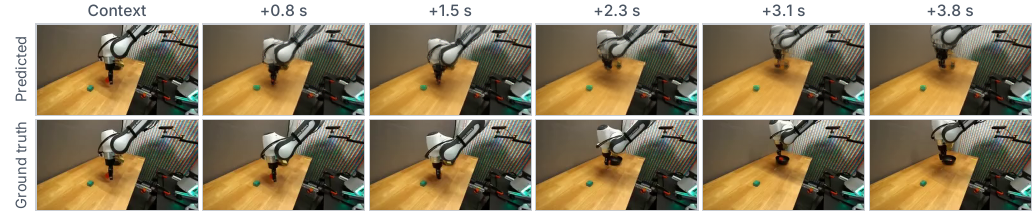}
\caption{\textbf{Decoded predictions on held-out DROID data.} Five autoregressive predictions of the patch-token model from one context frame (top), decoded into images, and the real frames (bottom).}
\label{fig:qual_droid}
\end{figure*}

\vspace{1.2mm}
\noindent\textbf{Robustness to changes in the agent.} Since \ours separates the agent's dynamics from the environment's, it can adapt to changes in the agent without retraining. We test this on OGBench \cubeenv lift by changing the robot's controller at test time, either scaling the stiffness gains $K_p$ of the arm's joint-space PD controller by a factor $\alpha$ (and the damping gains $K_v$ by $\sqrt{\alpha}$ to keep the damping ratio), or changing the control frequency, \ie, how long each action is applied, from the 20\,Hz used in training to 10, 15 or 25\,Hz. Since the operator makes these changes, their values are known, and \ours updates its analytical ego model at run time without retraining, an adaptation that is not possible for the other methods. Its performance thus changes only minimally, while that of the baselines changes significantly (\cref{tab:robustness}). For example, scaling the gains by 0.5 drops AD-WM by 21 percentage points but \ours by only 4, and increasing the control frequency by 5\,Hz drops AD-WM by 17 points but \ours by only 5.

\begin{table*}[t]
\centering
\small
\setlength{\tabcolsep}{1pt}
\subcaptionbox{Conditioning of the environment interaction predictor.\label{tab:abl_cond}}{%
\begin{tabular}{lccc|c}
\toprule
Conditioning & Lift & Place & P\&P & Avg. \\
\midrule
keypoints + wrist yaw + gripper (ours) & \cellcolor{gray!15}\textbf{0.89} & 0.65 & 0.85 & \cellcolor{gray!15}\textbf{0.80} \\
end-eff. pos. + wrist yaw + gripper & 0.86 & 0.63 & \cellcolor{gray!15}\textbf{0.87} & 0.78 \\
keypoints + gripper & \cellcolor{gray!15}\textbf{0.89} & \cellcolor{gray!15}\textbf{0.66} & 0.58 & 0.71 \\
joint pos./vel. + gripper pos./vel. & 0.46 & 0.54 & 0.37 & 0.46 \\
\bottomrule
\end{tabular}}
\quad
\subcaptionbox{Components of \ours.\label{tab:abl_comp}}{%
\begin{tabular}{lccc|ccc|c}
\toprule
Method & Agent state & Ego model & Agent loss & Lift & Place & P\&P & Avg. \\
\midrule
\ours & \cmark & \cmark & \cmark & \cellcolor{gray!15}\textbf{0.89} & \cellcolor{gray!15}\textbf{0.65} & \cellcolor{gray!15}\textbf{0.85} & \cellcolor{gray!15}\textbf{0.80} \\
\quad w/o agent loss & \cmark & \cmark & \xmark & 0.00 & 0.22 & 0.00 & 0.08 \\
\quad w/o agent & \cmark & \xmark & \cmark & 0.56 & 0.64 & 0.79 & 0.66 \\
AD-WM~\cite{qiu2026ad} & \xmark & \xmark & \xmark & 0.35 & 0.64 & 0.62 & 0.54 \\
\bottomrule
\end{tabular}}
\caption{\textbf{Ablations on conditioning and architecture components.} All models are trained and evaluated on OGBench \cubeenv, with 100 episodes per task for lift, place, and pick-and-place (P\&P). To save space, only the means over 5 planning seeds are shown; the standard deviations are in the supplementary material. (a) Conditioning the predictor on the keypoints, the wrist yaw, and the gripper gives the best results. (b) Using our ego model together with the agent states and the agent loss performs best.}
\vspace*{-0.1cm}
\label{tab:ablations}
\end{table*}

\vspace{1.2mm}
\noindent\textbf{Ego model accuracy.} \Cref{fig:ego_accuracy} shows the end-effector error of the ego model, rolled out open loop from the measured agent state with the recorded actions, on 400 held-out episodes of OGBench and 200 of DROID. On OGBench, the error stays below 1\,cm after 5\,s (100 steps). DROID is harder, since it was collected by different labs on robots that differ in friction, lag and other properties, and its measurements can be noisy. Still, the error reaches only about 5\,cm after 5\,s (65 steps). Moreover, during training on DROID, the ego model is rolled out for at most 10 steps (\cref{sec:impl}) before its intended states condition the learned interaction model, and over this horizon the error is only 0.67\,cm. Since each prediction corrects the agent state, the error does not accumulate beyond it, which also shows that \ours is not sensitive to errors in its analytical ego model.

\subsection{Applications on Real Robots}
To show that \ours also applies to real robots, we apply the patch-token model to two tasks, object grasp and object lift, with 10 episodes each over varied object locations. For object lift, every planning trajectory, including those of the baselines, is initialized with a scripted motion that moves down and then slightly up (\cref{sec:planning}). This motion is independent of the object's position, and executing it without our planning succeeds in no episode. As \cref{fig:realworld} shows, \ours succeeds in 80\% of the grasp and 40\% of the lift episodes, matching AD-WM$^*$ on grasp and exceeding both baselines on lift. Note that the original real-world implementations of V-JEPA~2-AC~\cite{assran2025v}, on which our V-JEPA~2.1-AC$^*$ is based, and of AD-WM~\cite{qiu2026ad} rely on manually provided ground-truth subgoals, whereas \ours uses none and still achieves 40\% on object lift.

\subsection{What Drives Success?}
\label{sec:ablations}
The preceding experiments show that separating the agent's ego model from the environment interaction model is a primary driver of the success of \ours.
Besides that, a second factor is how the intended states condition the predictor, namely by 3D keypoints (one per joint, plus the base and the pinch point), the wrist-rotation angle and the gripper opening (\cref{sec:interaction_model}). \Cref{tab:abl_cond} shows the effect of this choice on \cubeenv. Dropping the wrist rotation lowers the performance by about 9 percentage points, since the keypoints alone cannot represent the gripper's yaw. Keeping only the end-effector keypoint, with the wrist rotation and the gripper opening, leads to a small drop. Conditioning directly on the agent states (joint and gripper positions and velocities) leads to the largest drop, possibly because the predictor then has to inherently also learn the forward kinematics from the joints to the keypoints.

As described in \cref{sec:losses}, the prediction loss includes an agent loss term, which is essential for correcting the agent's state after it interacts with the environment, and switching it off lowers the performance to 8\% (\cref{tab:abl_comp}). Adding the agent state to AD-WM, as in \ours (w/o agent), raises the average success from 54\% to 66\%, and adding the ego model raises it further to 80\% (\cref{tab:abl_comp}), so the ego model accounts for more than half of the gain. The SIGReg, MI and inverse losses also contribute to the success of the model, as prior work~\cite{maes2026leworldmodel, qiu2026ad} has shown; we ablate them in the supplementary material.

\subsection{Qualitative Visualizations}
\label{sec:qualitative}
\noindent\textbf{Agent state prediction.} As described throughout the paper, the ego model's intended states ignore contact with the environment, and the interaction model corrects them (\cref{eq:interaction}). To show an example of this, \cref{fig:qual_contact} renders in the simulator both the intended agent states and those predicted by the interaction model (the predicted environment state is not used in this figure). When the gripper is commanded into the window of \sceneenv, the intended gripper passes through it, whereas the interaction model has learned that the window blocks the gripper and stops it there. The case without contact, in which the two coincide, and more examples are in the supplementary material.

\vspace{1.2mm}
\noindent\textbf{Decoded predictions on DROID.} \Cref{fig:qual_droid} shows five autoregressive predictions of our patch-token model from a single context frame of a held-out DROID episode, decoded into images with a separately trained decoder. The decoded frames closely follow the arm as it picks up a block and moves it to the bowl. More examples, including the wrist camera, are in the supplementary material.

\section{Conclusion}
In this work, we presented \ours, a world model that separates the agent's ego model from the model of its interaction with the environment. We showed that rolling out the agent's intended states with a minimal analytical model and using these states to condition a learned interaction predictor improves performance while requiring fewer parameters, and that it allows the model to adapt easily to changes in the agent. We also analyzed how each part of the framework contributes to its success, and showed preliminary evidence of its real-world applicability, which future work can extend to more tasks. Beyond our simulated BEV driving task, applying the separation to real cars is an interesting direction for future work, as the complicated mechanics of the car would not need to be learned. More broadly, the framework can be extended to multi-agent settings, with the ego model serving as a template for modeling the other agents.

\section*{Acknowledgments}
The authors thank Amir Bar, Naren Devarakonda, David Fan, Mikael Henaff, Yilun Kuang, Jaskirat Singh, Basile Terver, Saining Xie, and Wancong Zhang for helpful discussions and valuable feedback.

{
    \small
    \bibliographystyle{ieeenat_fullname}
    \bibliography{main}
}

\clearpage
\appendix
\setcounter{section}{0}\setcounter{figure}{0}\setcounter{table}{0}\setcounter{equation}{0}
\renewcommand{\thesection}{S\arabic{section}}
\renewcommand{\thetable}{S\arabic{table}}
\renewcommand{\thefigure}{S\arabic{figure}}
\renewcommand{\theequation}{S\arabic{equation}}
\section*{Appendix}
This appendix gives the additional details and results for \ours. \Cref{supp:ego} details how the ego model rolls out the dynamics of the robot arms. \Cref{supp:arch,supp:data,supp:baselines,supp:training} describe the architectures, datasets, baselines and training. \Cref{supp:scaling,supp:ablations} give the predictor configurations of the scaling study and the full ablation results, including the training losses. \Cref{supp:losses,supp:planning} list the loss weights and the planning settings. \cref{supp:controller_changes} gives more details on the experiments on changes in the agent (Sec.~4.3 of the main paper), and \cref{supp:qualitative} shows more qualitative results. An accompanying video summarizes the paper and shows planning examples on every benchmark.

\section{Ego Model Rollout}
\label{supp:ego}

This section details how the ego model of the main paper (Sec.~3.1) maps the ego state $\bar{r}_k = \{\bar{q}_k, \dot{\bar{q}}_k, \bar{g}_k, \dot{\bar{g}}_k\}$ and the action $a_k$ to the next intended state $\bar{r}_{k+1}$. The dynamics of the agent are given in continuous time, as ordinary differential equations, and the ego model discretizes them by numerical integration, splitting each control step into $n$ substeps of length $\delta t$ with the action held fixed.

\vspace{1.2mm}
\noindent\textbf{From actions to targets.}
The action is first mapped to a joint-space target $q^*_k$ and a gripper target $g^*_k$. When $a_k$ is given in joint space, it specifies $q^*_k$ directly, either as an absolute joint position or as an offset from $\bar{q}_k$. When $a_k$ is given in the end-effector space, as a displacement of the end-effector pose, we apply the displacement to the current pose obtained by forward kinematics and solve inverse kinematics for $q^*_k$ by damped least squares, warm-started at $\bar{q}_k$.

\vspace{1.2mm}
\noindent\textbf{Robot dynamics.}
At substep $j$ of control step $k$, the joint state $(q_k^{(j)}, \dot{q}_k^{(j)})$ follows the manipulator equation with the PD control law of the main paper,
\begin{multline}
M(q_k^{(j)})\,\ddot{q}_k^{(j)} + C(q_k^{(j)}, \dot{q}_k^{(j)})\,\dot{q}_k^{(j)} + G(q_k^{(j)}) \\
= K_p (q^*_k - q_k^{(j)}) - K_v \dot{q}_k^{(j)},
\label{eq:supp_dynamics}
\end{multline}
with $q^*_k$ held fixed over the $n$ substeps of length $\delta t$. With stiff gains, explicit integration of the damping term is unstable at practical step sizes, so we treat it implicitly, replacing $K_v \dot{q}_k^{(j)}$ by $K_v(\dot{q}_k^{(j)} + \delta t\, \ddot{q}_k^{(j)})$, the damping at the end of the substep. Substituting into \cref{eq:supp_dynamics} and solving for $\ddot{q}_k^{(j)}$ gives, for each substep $j = 0, \dots, n-1$, starting from $q_k^{(0)} = \bar{q}_k$ and $\dot{q}_k^{(0)} = \dot{\bar{q}}_k$,
\begin{align}
\ddot{q}_k^{(j)} &= \big(M(q_k^{(j)}) + \delta t\, K_v\big)^{-1} \big(K_p (q^*_k - q_k^{(j)}) - K_v \dot{q}_k^{(j)} \nonumber\\
&\qquad - C(q_k^{(j)}, \dot{q}_k^{(j)})\dot{q}_k^{(j)} - G(q_k^{(j)})\big), \\
\dot{q}_k^{(j+1)} &= \dot{q}_k^{(j)} + \delta t\, \ddot{q}_k^{(j)}, \label{eq:supp_substep_v} \\
q_k^{(j+1)} &= q_k^{(j)} + \delta t\, \dot{q}_k^{(j+1)}, \label{eq:supp_substep_q}
\end{align}
a semi-implicit Euler step that uses the updated velocity for the position. After $n$ substeps, $(\bar{q}_{k+1}, \dot{\bar{q}}_{k+1}) = (q_k^{(n)}, \dot{q}_k^{(n)})$. The matrix $M + \delta t\, K_v$ is symmetric positive definite, so each substep solves a small, well-conditioned linear system. $M$ and the bias forces $C\dot{q} + G$ are evaluated at $q_k^{(j)}$ in every substep, the latter by the recursive Newton--Euler algorithm~\cite{lynch2017modern}.

\vspace{1.2mm}
\noindent\textbf{Gripper dynamics.}
The gripper opening follows a damped second-order servo toward $g^*_k$ with stiffness $k_g$ and damping $d_g$,
\begin{equation}
\ddot{g} = k_g\,(g^*_k - g) - d_g\,\dot{g},
\end{equation}
which we discretize over the same substeps with the same semi-implicit Euler scheme, treating the damping implicitly as for the arm:
\begin{align}
\dot{g}_k^{(j+1)} &= \frac{\dot{g}_k^{(j)} + \delta t\, k_g (g^*_k - g_k^{(j)})}{1 + \delta t\, d_g}, \\
g_k^{(j+1)} &= \mathrm{clip}\big(g_k^{(j)} + \delta t\, \dot{g}_k^{(j+1)}, 0, 1\big),
\end{align}
from $(g_k^{(0)}, \dot{g}_k^{(0)}) = (\bar{g}_k, \dot{\bar{g}}_k)$ to $(\bar{g}_{k+1}, \dot{\bar{g}}_{k+1}) = (g_k^{(n)}, \dot{g}_k^{(n)})$.

\vspace{1.2mm}
\noindent\textbf{Instantiation on OGBench (UR5e).}
Actions are end-effector commands $a_k = (\Delta p_k, \Delta\psi_k, \Delta g_k)$: a position displacement, a change of yaw, and a change of gripper opening. The target pose keeps the gripper pointing down, with its position clipped to the workspace, and the gripper target is $g^*_k = \mathrm{clip}(\bar{g}_k + \Delta g_k, 0, 1)$. The control step is $\Delta t = 50$\,ms. For the training conditioning, it is integrated with $n = 25$ substeps of $\delta t = 2$\,ms, the physics step of the simulator, with 20 inverse-kinematics iterations per step. During planning, it is integrated more coarsely for speed, with $n = 5$ substeps of $\delta t = 10$\,ms and 5 inverse-kinematics iterations for faster inference. The gains are $K_p = \mathrm{diag}(4500, 4500, 4500, 2000, 2000, 500)$ and $K_v = \mathrm{diag}(400, 400, 400, 100, 100, 100)$.

\vspace{1.2mm}
\noindent\textbf{Instantiation on the Franka robot (DROID).}
DROID~\cite{khazatsky2024droid} commands the end effector with Cartesian velocities and the gripper with an opening target. We convert each command to a joint target $q^*_k$ with damped least-squares inverse kinematics and roll the arm out with the Franka's joint-impedance control law, whose gains depend on the arm's configuration. The ego model also includes joint friction, a short lag on the joint target and a small uncompensated payload at the flange, and its parameters are fit to recorded motion on held-out DROID episodes. Each control step of about 77\,ms (nominally 15\,Hz, about 13\,Hz in practice) is integrated with $n = 10$ substeps, and the gripper opening follows its command at a limited rate.

\vspace{1.2mm}
\noindent\textbf{Instantiation on BEV navigation (car).}
The ego state is $r_k = \{x_k, y_k, \psi_k, v_k\}$, with the position in meters in a world frame centered on the intersection, the heading $\psi_k$, and the speed $v_k$. The action $a_k = (a_{k,0}, a_{k,1}) \in [-1, 1]^2$ sets the acceleration $\alpha_k = 5\,a_{k,0}$\,m/s$^2$ and the front-wheel steering angle $\delta_k = \tfrac{\pi}{4}\,a_{k,1}$\,rad. We use the kinematic bicycle model~\cite{rajamani2006vehicle} with the reference point at the car's center,
\begin{align}
\dot{x} = v\cos(\psi+\beta),\quad \dot{y} = v\sin(\psi+\beta), \nonumber \\  \dot{\psi} = \tfrac{2}{L}\, v\sin\beta,\quad \dot{v} = \alpha,
\end{align}
where $\beta = \arctan\big(\tfrac{1}{2}\tan\delta\big)$ is the slip angle at the center and $L = 5$\,m the wheelbase. Both commands are held fixed over the control step of $\Delta t = 0.2$\,s (5\,Hz), which is integrated with $n = 3$ substeps of $\delta t = 1/15$\,s. We discretize it with the forward Euler method; starting from $r_k^{(0)} = r_k$, each substep updates
\begin{equation}
\begin{aligned}
x_k^{(j+1)} &= x_k^{(j)} + v_k^{(j)} \cos\big(\psi_k^{(j)} + \beta_k\big)\,\delta t,\\
y_k^{(j+1)} &= y_k^{(j)} + v_k^{(j)} \sin\big(\psi_k^{(j)} + \beta_k\big)\,\delta t,\\
\psi_k^{(j+1)} &= \psi_k^{(j)} + \tfrac{2}{L}\, v_k^{(j)} \sin\beta_k\,\delta t,\\
v_k^{(j+1)} &= v_k^{(j)} + \alpha_k\,\delta t,
\end{aligned}
\end{equation}
with $\beta_k$ the slip angle for $\delta_k$ and the speed limited to $|v| \le 40$\,m/s. After $n$ substeps, $\bar{r}_{k+1} = r_k^{(n)}$. The model contains no contact with other cars or the road edge. In the interaction model, the heading is represented by $(\cos\psi_k, \sin\psi_k)$, so the agent state is 5-D, used without normalization.

\vspace{1.2mm}
\noindent\textbf{Note on modeling the controller.} One could give the agent a better controller, \eg, by further calibrating its gains and adding gravity compensation, so that it reaches its targets faster and more exactly. Our aim, however, is to model the dynamics of the systems in the datasets as they are, so the ego model reproduces the agent's actual controller rather than an idealized one. On OGBench~\cite{park2025ogbench}, the arm controller has no gravity compensation. The ego model uses a similar model and with the gains, inertias and gravity of the simulated robot. For DROID, we use the standard Franka kinematics and inertial model with the joint-impedance control law identified from the data, and fit its free parameters (gains, command timing, friction, latency and an unmodeled flange payload) to held-out DROID trajectories, selecting the best fit.

\section{Interaction Model: Architecture Details}
\label{supp:arch}

\noindent\textbf{CLS-token states (OGBench).}
The encoder is a ViT-Tiny~\cite{dosovitskiy2020image} with patch size 14, applied to $224\times224$ images and trained from scratch. Its CLS token passes through a projector (an MLP with one hidden layer of width 2048 and batch normalization) to the 192-D environment state $e_k$. Each frame is represented by one token $s_k = [e_k; r_k]$, which concatenates $e_k$ with the 14-D agent state $r_k$ (six joint angles, six joint velocities, the gripper opening and its velocity). The predictor is a causal transformer over a history of three frames. On \cubeenv, it has depth 3, width 96, 8 attention heads and an MLP width of 1024 (2.02M parameters with the output projection); on \sceneenv, depth 3, width 192, 16 heads and an MLP width of 2048 (6.30M). An output MLP maps the predictor's output back to the 206-D state residual, which is split into the environment and robot residuals.

\vspace{1.2mm}
\noindent\textbf{CLS-token states (HighwayEnv).}
The HighwayEnv model uses the CLS-token architecture of OGBench \cubeenv, with the same ViT-Tiny encoder, projector and predictor (depth 3, width 96, 8 heads, MLP width 1024; 2.00M parameters). The agent state is the 5-D vector $(x, y, \cos\psi, \sin\psi, v)$, so each frame is a 197-D token.

\vspace{1.2mm}
\noindent\textbf{Patch-level states (DROID).}
The encoder is a frozen V-JEPA~2.1~\cite{mur2026v} ViT-g/16 applied to single frames, and its 1408-D patch features are layer-normalized without affine parameters. Each frame is resized to $256\times144$ (no crop), which gives $16\times9 = 144$ patches per view. We use two views, the left exterior and the wrist camera, whose patches are concatenated along the token axis (288 per frame) and marked with a learned per-view embedding. The predictor is V-JEPA~2-AC's action-conditioned predictor~\cite{assran2025v} (width 1024, depth 24, 16 heads, MLP ratio 4) with frame-causal attention and 3D rotary position embeddings over time, rows and columns. Each frame contributes a conditioning token, an agent-state token and its 288 patch tokens. The agent-state token embeds the raw 16-D measured state (seven joint angles, seven joint velocities, gripper opening and velocity) with a linear layer. The predictor outputs residuals for the patch features, $z_{k+\mathcal{K}} = z_k + \delta z$, and for the agent state, read from the agent-state token. The predictor, including the conditioning and state layers, has 309.7M trainable parameters.

\vspace{1.2mm}
\noindent\textbf{Conditioning.}
In all three experimental benchmarks, the standardized conditioning $\bar{\mathbf{r}}^{\mathrm{kp}}_{k\to k+\mathcal{K}}$ (Sec.~3.2 of the main paper) is compressed by a linear layer to a small bottleneck and expanded by an MLP to the predictor width. It holds one entry for each intended state $r_k, \bar{r}_{k+1}, \dots, \bar{r}_{k+\mathcal{K}}$, and only the features of these entries differ between benchmarks. On OGBench, each entry has 8 3D keypoints in the camera frame (the base, the six joints and the pinch point), the wrist-rotation angle and the gripper opening (26 features in total). With $\mathcal{K} = 5$, there are 6 entries, and the bottleneck dimension is 10 on \cubeenv and 16 on \sceneenv. On HighwayEnv, each entry has the four corners of the car's $5\times2$\,m box in image pixels, $\cos\psi$, $\sin\psi$ and $v$ (11 features in total). With $\mathcal{K} = 10$, there are 11 entries, and the bottleneck dimension is 10. On DROID, each entry has 9 3D keypoints in the robot base frame (the base, the seven joints and the pinch point), the angle of joint 7 and the gripper opening (29 features in total). With $\mathcal{K} = 10$, there are 11 entries, and the bottleneck dimension is 64. The result modulates every predictor block through AdaLN~\cite{peebles2023scalable} on OGBench and HighwayEnv, and enters as a conditioning token on DROID.

\vspace{1.2mm}
\noindent\textbf{History and rollout.}
On OGBench, each training sample has a history of three frames, each followed by an action block of $\mathcal{K}=5$ control steps, and the predictor is trained with teacher forcing to predict the next state of every frame from the states up to it, as in LeWM~\cite{maes2026leworldmodel}. On HighwayEnv, each training sample has a history of five frames, each followed by an action block of $\mathcal{K}=10$ control steps (2\,s), and the predictor is trained in the same way, with an additional rollout loss that predicts the five states autoregressively from the first frame alone. On DROID, each training sample also has a history of five frames, each followed by an action block of $\mathcal{K}=10$ commands, and the predictor is trained in the same way with the frame-causal attention of V-JEPA~2-AC, with an additional rollout loss over two autoregressive predictions from the first frame, which feeds back the predicted environment and agent states. At planning time, the model starts from a single observed frame and is rolled out for five predictions on all three benchmarks, covering 25 control steps on OGBench and 50 on HighwayEnv and DROID, while it keeps the last three, five and five states, respectively, as history.

\section{Datasets}
\label{supp:data}
\noindent\textbf{OGBench.} \cubeenv is OGBench's single-cube manipulation task with a UR5e robot and a Robotiq 2F-85 gripper; \sceneenv uses the same robot to operate a drawer, a window, buttons and a cube. Following LeWM, we collect 10{,}000 expert episodes of 200 steps (2M frames) for each with OGBench's plan-based expert oracle, rendered at $224\times224$ from a front camera.

\vspace{1.2mm}
\noindent\textbf{HighwayEnv.} The task is built on the intersection environment of highway-env~\cite{highwayenv}, with three stopped cars as obstacles. The car stops, as on contact, when it hits a stopped car or when its center leaves the road. We collect 20{,}000 episodes of up to 80 control steps at 5\,Hz (1{,}554{,}616 frames), rendered at $224\times224$ from a fixed top-down camera that covers 76\,m. Out of every ten episodes, five come from a clean expert, three from a noisy expert, and two are exploration episodes. A further 500 episodes form the test set. We evaluate on the first 100 clean-expert test episodes.

\vspace{1.2mm}
\noindent\textbf{DROID.} We build the dataset directly from the raw DROID 1.0.1 release, which provides, for every episode, a trajectory file with the robot states and commands and an MP4 video per camera. We use the left exterior and the wrist camera, whose videos hold one frame per control step (nominally 15\,Hz, about 13\,Hz in practice), and resize them to $256\times144$. We keep an episode only if its trajectory file is readable, both videos have exactly one frame per control step, aligned with the robot data, and it is long enough for a training clip. As a further consistency check, its joint states and length must agree exactly with DROID's LeRobot release~\cite{lerobot_droid_1_0_1}. We further drop 29 episodes where the underlying controller uses a different stiffness. This keeps 69{,}570 episodes, and holding out every 50th episode gives 68{,}180 training and 1{,}390 validation episodes.

\section{Baselines}
\label{supp:baselines}
\noindent\textbf{OGBench.} Every method plans from the goal image alone. LeWM uses AD-WM's reproduction recipe~\cite{qiu2026ad}. INTACT~\cite{sun2026intact} is retrained with its released single-task recipe and planned with CEM on its latent cost.

\vspace{1.2mm}
\noindent\textbf{HighwayEnv.} The baselines are trained on the same HighwayEnv data, with the same history, frame skip, prediction horizon and rollout loss as \ours, and planned with the same CEM settings, held actions and replanning. To fit the compute budget, DINO-WM~\cite{zhou2024dino} is trained for 10 epochs, and it is planned with its own cost, the mean squared error between the final predicted and goal patch features. 

Additionally, to test whether the baselines in Table~2 of the main paper fail only because of the 50-step horizon, we also start the same 100 test episodes (Sec.~4.2 and Table~2) but 20 or 30 control steps before the goal frame. The plan horizon equals this gap, at most twice the gap is executed (40 or 60 steps), and all other settings, including the models, are unchanged. \Cref{tab:supp_highway_horizon} shows that AD-WM rises above zero at the shorter horizons but stays far below \ours, while LeWM stays near zero at every horizon.

\begin{table}[t]
\centering
\small
\begin{tabular}{lccc}
\toprule
& \multicolumn{3}{c}{Control steps from start to goal} \\
Method & 20 & 30 & 50 \\
\midrule
LeWM & 0.00{\scriptsize$\pm$0.01} & 0.00{\scriptsize$\pm$0.00} & 0.00{\scriptsize$\pm$0.00} \\
AD-WM & 0.12{\scriptsize$\pm$0.02} & 0.12{\scriptsize$\pm$0.01} & 0.00{\scriptsize$\pm$0.00} \\
\ours & \cellcolor{gray!15}\textbf{0.84}{\scriptsize$\pm$0.00} & \cellcolor{gray!15}\textbf{0.96}{\scriptsize$\pm$0.01} & \cellcolor{gray!15}\textbf{0.71}{\scriptsize$\pm$0.02} \\
\bottomrule
\end{tabular}
\caption{\textbf{HighwayEnv success for different start-to-goal horizons} (100 intersection tasks, mean\,$\pm$\,std over 5 planning seeds). 50 steps is the setting of Table~2 of the main paper.}
\label{tab:supp_highway_horizon}
\end{table}

\vspace{1.2mm}
\noindent\textbf{DROID.} Both baselines (AD-WM$^*$ and V-JEPA~2.1-AC$^*$) use the frozen V-JEPA~2.1 encoder and the V-JEPA~2-AC predictor (depth 24, width 1024), with the exterior and wrist views, as \ours. Their predictor is conditioned on the normalized block of the ten 7-D commands of each prediction through a linear layer, and it receives no agent state. AD-WM$^*$ predicts residuals and has inverse and MI heads, with the same weights as \ours, whereas V-JEPA~2.1-AC$^*$ predicts the next patch features directly. Both are trained with the teacher-forced and two-step rollout $\ell_1$ losses for 25k steps with a batch size of 56.

\section{Training Details}
\label{supp:training}
\noindent\textbf{OGBench.} \ours trains for 10 epochs with AdamW~\cite{loshchilov2017decoupled} (learning rate $5\times10^{-5}$, weight decay $10^{-3}$), a linear warmup over the first 1\% of steps followed by cosine annealing~\cite{smith2019super} to zero, a batch size of 128, gradient clipping at 1.0, and bf16 precision. Each baseline is trained with its own released recipe. 

\vspace{1.2mm}
\noindent\textbf{HighwayEnv.} The HighwayEnv model is trained with the same optimizer settings as on OGBench (10 epochs, AdamW with a learning rate of $5\times10^{-5}$, batch size 128), for 28{,}579 steps in total.

\vspace{1.2mm}
\noindent\textbf{Patch-token model (DROID).} The model is trained for 25k steps with a batch size of 56 and AdamW, using a warmup--stable--decay schedule with a peak learning rate of $4.25\times10^{-4}$.

\section{Predictor Scaling}
\label{supp:scaling}
\Cref{tab:supp_scaling} lists the predictor configurations of the size study on OGBench \cubeenv (Sec.~4.3 and Fig.~5 of the main paper).
\begin{table}[h]
\centering
\small
\begin{tabular}{ccccc}
\toprule
Depth & Width & Heads & MLP width & Parameters \\
\midrule
1 & 32 & 3 & 384 & 0.56M \\
2 & 64 & 5 & 640 & 0.97M \\
3 & 96 & 8 & 1024 & 2.02M \\
4 & 128 & 11 & 1408 & 4.03M \\
6 & 192 & 16 & 2048 & 11.69M \\
8 & 256 & 21 & 2688 & 26.27M \\
\bottomrule
\end{tabular}
\caption{Predictor configurations of the size study on OGBench \cubeenv.}
\label{tab:supp_scaling}
\end{table}

\section{Additional Ablation Results}
\label{supp:ablations}

\noindent\textbf{Training losses.} \Cref{tab:supp_loss_ablations} ablates the effect of the SIGReg, MI and inverse losses for \ours on \cubeenv, switching off one loss at a time, with all other settings unchanged. Without SIGReg, the average success rate drops to 15\%, and lift fails entirely due to representation collapse. Removing the inverse or the MI loss lowers the average to 75\% and 67\%, and removing both lowers it further, to 50\%.

\begin{table*}[t]
\centering
\small
\begin{tabular}{ccc|cccc}
\toprule
Inverse loss & MI loss & SIGReg & Lift & Place & Pick and place & Avg. \\
\midrule
\cmark & \cmark & \cmark & \cellcolor{gray!15}\textbf{0.89}{\scriptsize$\pm$0.03} & \cellcolor{gray!15}\textbf{0.65}{\scriptsize$\pm$0.01} & \cellcolor{gray!15}\textbf{0.85}{\scriptsize$\pm$0.01} & \cellcolor{gray!15}\textbf{0.80}{\scriptsize$\pm$0.01} \\
\xmark & \cmark & \cmark & 0.82{\scriptsize$\pm$0.01} & 0.61{\scriptsize$\pm$0.01} & 0.81{\scriptsize$\pm$0.03} & 0.75{\scriptsize$\pm$0.01} \\
\cmark & \xmark & \cmark & 0.62{\scriptsize$\pm$0.04} & 0.62{\scriptsize$\pm$0.02} & 0.76{\scriptsize$\pm$0.04} & 0.67{\scriptsize$\pm$0.02} \\
\xmark & \xmark & \cmark & 0.45{\scriptsize$\pm$0.01} & 0.54{\scriptsize$\pm$0.01} & 0.51{\scriptsize$\pm$0.04} & 0.50{\scriptsize$\pm$0.02} \\
\cmark & \cmark & \xmark & 0.00{\scriptsize$\pm$0.00} & 0.27{\scriptsize$\pm$0.02} & 0.18{\scriptsize$\pm$0.02} & 0.15{\scriptsize$\pm$0.01} \\
\bottomrule
\end{tabular}
\caption{\textbf{Training-loss ablations on \cubeenv} (100 episodes per task, mean\,$\pm$\,std over 5 planning seeds; the average is taken per seed).}
\label{tab:supp_loss_ablations}
\end{table*}

\Cref{tab:supp_ablations} reports the ablations on OGBench \cubeenv from the main paper (Sec.~4.5 and Table~4) with the standard deviations over the 5 planning seeds.

\begin{table*}[t]
\centering
\small
\begin{tabular}{llcccc}
\toprule
Variant & Conditioning & Lift & Place & Pick \& place & Avg. \\
\midrule
\ours & keypoints + wrist + gripper & \cellcolor{gray!15}\textbf{0.89}{\scriptsize$\pm$0.03} & 0.65{\scriptsize$\pm$0.01} & 0.85{\scriptsize$\pm$0.01} & \cellcolor{gray!15}\textbf{0.80}{\scriptsize$\pm$0.01} \\ 
\quad w/o wrist angle & keypoints + gripper & \cellcolor{gray!15}\textbf{0.89}{\scriptsize$\pm$0.03} & \cellcolor{gray!15}\textbf{0.66}{\scriptsize$\pm$0.02} & 0.58{\scriptsize$\pm$0.03} & 0.71{\scriptsize$\pm$0.02} \\ 
\quad joint space & joint pos./vel. + gripper pos./vel. & 0.46{\scriptsize$\pm$0.04} & 0.54{\scriptsize$\pm$0.01} & 0.37{\scriptsize$\pm$0.01} & 0.46{\scriptsize$\pm$0.01} \\ 
\quad end effector only & end-effector pos. + wrist + gripper & 0.86{\scriptsize$\pm$0.02} & 0.63{\scriptsize$\pm$0.01} & \cellcolor{gray!15}\textbf{0.87}{\scriptsize$\pm$0.03} & 0.78{\scriptsize$\pm$0.01} \\ 
\midrule
\ours w/o agent loss & keypoints + wrist + gripper & 0.00{\scriptsize$\pm$0.00} & 0.22{\scriptsize$\pm$0.05} & 0.00{\scriptsize$\pm$0.01} & 0.08{\scriptsize$\pm$0.01} \\ 
No ego model & raw actions & 0.56{\scriptsize$\pm$0.03} & 0.64{\scriptsize$\pm$0.01} & 0.79{\scriptsize$\pm$0.03} & 0.66{\scriptsize$\pm$0.02} \\ 
AD-WM & raw actions (released recipe) & 0.35{\scriptsize$\pm$0.03} & 0.64{\scriptsize$\pm$0.01} & 0.62{\scriptsize$\pm$0.02} & 0.54{\scriptsize$\pm$0.01} \\
\bottomrule
\end{tabular}
\caption{\textbf{Ablations on OGBench \cubeenv with standard deviations} (100 episodes per task, mean\,$\pm$\,std over 5 planning seeds); Table~4 of the main paper reports the means.}
\label{tab:supp_ablations}
\end{table*}

\section{Loss Weights}
\label{supp:losses}
The agent-loss weight is $\lambda_r = 1$ throughout. On OGBench \cubeenv, $\lambda_{\text{inv}} = 0.1$, $\lambda_{\text{MI}} = 0.03$ with $\beta = 1$, and $\lambda_{\text{SIG}} = 0.09$. On OGBench \sceneenv, $\lambda_{\text{inv}} = 1$, $\lambda_{\text{MI}} = 10^{-4}$ with $\beta = 0.01$, and $\lambda_{\text{SIG}} = 0.09$. On DROID, the environment term is the $\ell_1$ distance between layer-normalized patch features, $\lambda_{\text{inv}} = 0.1$, $\lambda_{\text{MI}} = 3.33\times10^{-6}$ with $\beta = 0.1$, $\lambda_{\text{roll}} = 1$, and SIGReg is not used. On HighwayEnv, $\lambda_{\text{inv}} = 0.1$, $\lambda_{\text{MI}} = 0.03$ with $\beta = 1$, $\lambda_{\text{SIG}} = 0.09$, and $\lambda_{\text{roll}} = 1$, where the rollout loss compares five autoregressive predictions from the first frame of the window with the observed states. On OGBench, the inverse and MI heads are MLPs on the concatenated current and predicted states; on DROID, they are small cross-attention heads (width 256, depth 2, 4 heads) over the patch tokens. Both target the action block as given by the dataset.

\section{Planning Details}
\label{supp:planning}

\noindent\textbf{OGBench.}
CEM optimizes one action per control step in the normalized action space, starting from a Gaussian distribution with zero mean and unit standard deviation. On \cubeenv, it draws 300 samples per iteration for 30 iterations and refits the Gaussian to the 30 lowest-cost samples (elites); on \sceneenv, it draws 1000 samples for 60 iterations with the same 30 elites. The horizon is five predictions of $\mathcal{K}=5$ control steps (25 steps) for lift, place and the \sceneenv tasks, and twelve predictions (60 steps) for pick and place. The planned sequence is executed open loop. The cost uses the environment state only. To speed up planning, the ego model integrates each 50\,ms control step with $n = 5$ substeps of 10\,ms instead of the 25 used for training.

\vspace{1.2mm}
\noindent\textbf{Diffusion-policy initialization (pick and place).}
The diffusion policy~\cite{chi2025diffusion} is conditioned on the current and goal images of the external camera and predicts the 60 actions of the task; it is trained on the same OGBench data. One policy sample seeds the first CEM population of 300 candidates, which contains the sample itself, six noisy copies of it at each standard deviation in $\{0.05, 0.1, 0.2, 0.4, 0.7, 1.0\}$, and 263 candidates from the standard Gaussian. CEM improves upon this initialization as described above.

\vspace{1.2mm}
\noindent\textbf{Pick and place without the diffusion policy.} For reference, we also plan the same 100 pick-and-place tasks from the zero-mean initialization used for the other OGBench tasks, with all other settings unchanged. Without the diffusion policy, the 60-step task is hard for every method (\cref{tab:supp_pnp_init}). \ours still succeeds most often.

\begin{table}[t]
\centering
\small
\setlength{\tabcolsep}{4pt}
\begin{tabular}{lcc}
\toprule
& \multicolumn{2}{c}{CEM initialization} \\
Method & Zero mean & Diffusion policy \\
\midrule
LeWM & 0.01{\scriptsize$\pm$0.00} & 0.42{\scriptsize$\pm$0.04} \\
INTACT & 0.01{\scriptsize$\pm$0.01} & 0.53{\scriptsize$\pm$0.03} \\
AD-WM & 0.03{\scriptsize$\pm$0.01} & 0.62{\scriptsize$\pm$0.02} \\
\ours (w/o agent) & 0.02{\scriptsize$\pm$0.02} & 0.79{\scriptsize$\pm$0.03} \\
\ours & \cellcolor{gray!15}\textbf{0.13}{\scriptsize$\pm$0.02} & \cellcolor{gray!15}\textbf{0.85}{\scriptsize$\pm$0.01} \\
\bottomrule
\end{tabular}
\caption{\textbf{\cubeenv pick and place with and without the diffusion-policy initialization} (100 tasks, 60 steps, mean\,$\pm$\,std over 5 planning seeds). The diffusion-policy column is the setting of Table~1 of the main paper.}
\label{tab:supp_pnp_init}
\end{table}

\vspace{1.2mm}
\noindent\textbf{HighwayEnv.}
CEM draws 300 samples for 30 iterations and refits the Gaussian to the 30 lowest-cost samples, starting from zero mean and unit standard deviation in the normalized action space. Each decision variable is one 2-D action held over a block of $\mathcal{K}=10$ control steps, so CEM optimizes 10 variables over the horizon of five predictions (50 control steps, 10\,s). We execute one block, take a new observation and the measured agent state, and replan with the same 50-step horizon, for up to 100 executed control steps; each plan is warm-started with the unexecuted blocks of the previous one. The cost is the squared $\ell_2$ distance between the final predicted environment state and that of the goal image. All methods use the same planner.

\begin{figure*}[t]
\centering
\includegraphics[width=\textwidth]{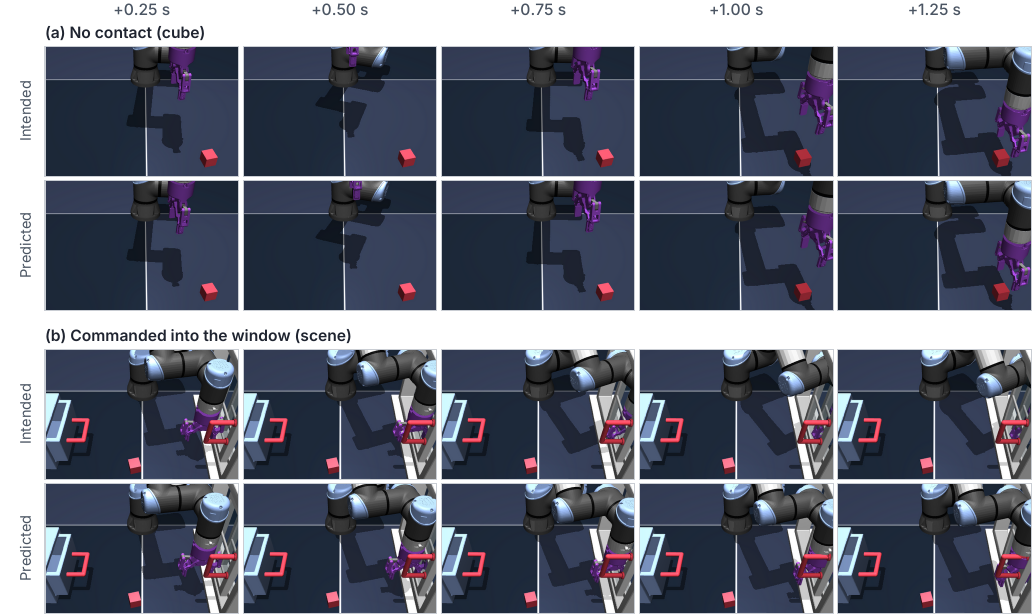}
\caption{\textbf{Full sequences of the intended vs.\ predicted agent states} of Fig.~3 of the main paper, rendered in the simulator every 5 control steps. (a) Without contact, the two agree. (b) When the gripper is commanded to go right, into the window, the intended gripper passes through it, whereas the predicted gripper stops at the window.}
\label{fig:supp_qual_contact_full}
\end{figure*}

\vspace{1.2mm}
\noindent\textbf{Real robot.}
Each decision variable is one 7-D command held over a block of $\mathcal{K}=10$ commands (nominally 15\,Hz, about 13\,Hz in practice), so CEM optimizes $5\times7$ variables over the horizon of five predictions (50 commands), and the robot executes the ten identical commands of a block before replanning. CEM draws 800 samples for 10 iterations with 10 elites. For object grasp, the CEM Gaussian starts from zero mean in the normalized action space. For object lift, its mean is instead a scripted motion that moves the gripper down and then slightly up; this motion is independent of the object and only initializes the motion. The initial standard deviation is 0.5 to 1.0 for the arm and 0.5 for the gripper. We execute one block, observe, and replan with a horizon shortened by one block, which gives five plans per episode. The cost is the mean $\ell_1$ distance between the predicted and goal patch features of the exterior and wrist cameras. The planned gripper value is thresholded at 0.7 during execution into an open or close command.

\section{Experiments on Changes in the Agent}
\label{supp:controller_changes}
As described in Sec.~4.3 and Table~3 of the main paper, we run two experiments with changes in the agent's controller on \cubeenv lift: scaling the controller gains and changing the control frequency. In both, the ego model of \ours adapts without any finetuning.

\vspace{1.2mm}
\noindent\textbf{Gain scaling.} We scale the stiffness gains $K_p$ of the arm's PD controller by a factor $\alpha \in \{0.5, 2, 4\}$ and the damping gains $K_v$ by $\sqrt{\alpha}$. This changes the stiffness of the controller, \ie, how fast and how firmly the arm tracks each target, while keeping its damping ratio. \ours adapts to this change without any finetuning.

\vspace{1.2mm}
\noindent\textbf{Control frequency.} The training data is collected at a control frequency of 20\,Hz, so 20 different actions are sequentially applied per second. The internal PD controller runs at 500\,Hz, so each action is held for 25 controller steps, which correspond to the substeps of \cref{eq:supp_substep_v,eq:supp_substep_q}. When the control frequency is changed to 10\,Hz, only 10 actions are applied per second, while the PD controller still runs at 500\,Hz, so each action is held for 50 steps. Similarly, each action is held for 33 steps at 15\,Hz and for 20 steps at 25\,Hz. \ours again adapts to this change without any finetuning and shows a minimal drop in performance.

\section{Additional Qualitative Results}
\label{supp:qualitative}
\begin{figure*}[t]
\centering
\includegraphics[width=\textwidth]{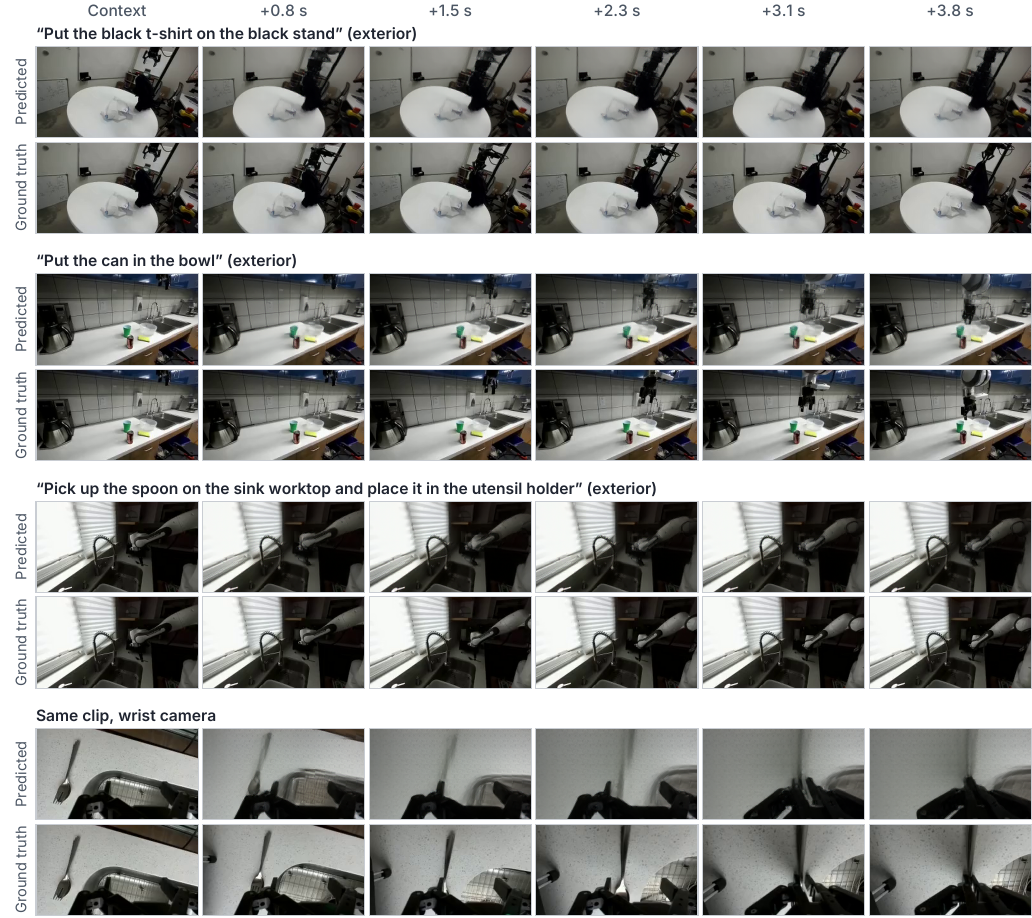}
\caption{\textbf{Decoded predictions on held-out DROID data.} Five autoregressive predictions of the patch-token model from one context frame (top), decoded into images, and the real frames (bottom).}
\label{fig:supp_qual_droid}
\end{figure*}

\Cref{fig:supp_qual_contact_full} shows the full sequence of the window setting from Fig.~3 of the main paper together with a scenario without contact, in which the intended and predicted agent states coincide.
\Cref{fig:supp_qual_droid} shows more decoded predictions of the patch-token model on held-out DROID episodes.

\end{document}